\documentclass[letterpaper, 10 pt, conference]{ieeeconf}
\IEEEoverridecommandlockouts

\usepackage{cite}
\usepackage{amsmath,amssymb,amsfonts}
\usepackage{graphicx}
\usepackage{textcomp}
\usepackage{xcolor}
\usepackage{algorithm}
\usepackage{algpseudocode}
\usepackage{multirow}
\usepackage{booktabs}
\usepackage{caption}
\usepackage{subcaption}
\usepackage{tabularx}
\usepackage{hyperref}
\usepackage{float}

\def\BibTeX{{\rm B\kern-.05em{\sc i\kern-.025em b}\kern-.08em
    T\kern-.1667em\lower.7ex\hbox{E}\kern-.125emX}}

\begin{document}
\AddToHookNext{shipout/foreground}{%
  \put(48,-743){\makebox(0,0)[lt]{\parbox[t]{516bp}{%
    \normalfont\fontsize{7.3}{8.4}\selectfont
    Author accepted manuscript. IROS 2026, pp.~8648--8655. Published version: \url{https://doi.org/10.1109/IROS61738.2026.11777147}\par
    \noindent\textcopyright~2026 IEEE. Personal use of this material is permitted. Permission from IEEE must be obtained for all other uses, in any current or future media, including reprinting/republishing this material for advertising or promotional purposes, creating new collective works, for resale or redistribution to servers or lists, or reuse of any copyrighted component of this work in other works.%
  }}}%
}

\title{Unsupervised Vision-Action Misbehavior Detection for\\ Iterative Cleaning of Training Data in Autonomous Driving}

\author{Yuang Geng$^{1}$, Zhongzheng Ren Zhang$^{1}$, Jianan Gu$^{1}$, Boyang Zhang$^{2}$, Kang Yang$^{1*}$, and Ivan Ruchkin$^{1}$
\thanks{$^{1}$Trustworthy Engineered Autonomy (TEA) Lab, Department of Electrical and Computer Engineering, University of Florida, Gainesville, FL 32611, USA. {\tt\small \{yuang.geng, renzhongzh.zhang, jianangu, yang.kang, iruchkin\}@ufl.edu} }
\thanks{$^{2}$Department of Electrical and Computer Engineering, Boston University, Boston, MA 02215, USA. {\tt\small theostnc@bu.edu}}
\thanks{$^{*}$Corresponding author: Kang Yang (yang.kang@ufl.edu).}
\thanks{This work was supported in part by the NSF Grant CNS 2513076. Any opinions, findings, or conclusions expressed in this material are those of the authors and do not necessarily reflect the views of the National Science Foundation (NSF) or the U.S. Government.}
}

\maketitle
\begin{abstract}
Imitation Learning for autonomous driving depends critically on high-quality expert demonstrations. 
However, real-world training data collection inevitably contains behavioral anomalies where visual context and human actions are mismatched (e.g., turning left when the lane is straight).
Some of these misbehaviors are difficult to detect because they carry no labels and are defined by the image--action relationship rather than by the images alone. 
Therefore, we propose a self-evolving training data framework through unsupervised vision-action misbehavior detection. 
We first introduce a dual-encoder autoencoder that jointly embeds images and actions into a shared latent space, combined with a novel latent reference loss that creates a clear reconstruction gap between normal and anomalous pairs. 
We further embed this autoencoder into an iterative pipeline: each cycle filters misbehaviors, trains a cleaner controller, and deploys it to autonomously collect higher-quality training data, progressively reducing the anomaly ratio. Validated on the realistic autonomous racing platform, our pipeline converges in four iterations, reducing the anomaly ratio from 20\% to under 5\% and closely matching the performance of an oracle controller.\\
Video summary: \url{https://youtu.be/6ZYYiV0l9ug}
\end{abstract}

\section{Introduction}

Imitation Learning (IL) enables autonomous vehicles to map image inputs directly to driving actions by mimicking human behaviors~\cite{lemero2022survey}. However, the reliability of IL depends heavily on \textit{the quality of training data}~\cite{belkhale2023data}. 
Most research on IL training data quality has focused on visual corruptions like camera malfunctions~\cite{zheng2022imitation, geng2025unsupervised}. 
However, a more nuanced and critical challenge is \textit{vision-action mismatch anomaly} among training data where experts behave inappropriately.

These vision-action mismatches directly corrupt the training dataset, leading to unsafe behavior in the trained controller.
Such misbehaviors are hard to avoid during training data collection, as drivers make mistakes, lose attention, or conduct suboptimal control~\cite{cao2022learning}.
For example, a human driver might steer left while the road ahead is straight. 
When these mismatched vision-action pairs are used to train controllers, controllers may inadvertently memorize these incorrect behaviors, leading to unsafe driving and potential collisions.
Therefore, ensuring an anomaly-free training dataset is critical for reliable IL.

Detecting and removing behavioral anomalies in the IL training dataset is difficult due to \textit{the lack of labels.}
Manual labeling of data quality is prohibitively expensive for a large-scale training dataset (e.g., labeling hours of driving video). 
Even when human-made labels are available, they may be inaccurate due to subjective judgments about misbehavior~\cite{plank2022problem}.
Traditional supervised or semi-supervised methods that rely on labeled or only normal data cannot address this problem~\cite{geng2025unsupervised}.
These circumstances necessitate a \textit{fully unsupervised} method that detects behavioral anomalies without \textit{any} human labels or knowledge of anomaly types.

While reconstruction-based autoencoders are commonly used for anomaly detection, they often fail to identify anomalies without labels because they tend to reconstruct both normal and abnormal samples accurately~\cite{kang-AE}.
Therefore, no clear distinction exists between them. 
Moreover, existing detection autoencoders rarely model the joint relationship between vision and action~\cite{geng2025unsupervised}.
Therefore, we propose a dual-encoder architecture that jointly embeds images and actions into a shared latent space. Moreover, we introduce a \textit{latent reference loss} to ensure the model accurately reconstructs normal pairs while intentionally failing on anomalies. This creates a clear reconstruction gap, enabling our unsupervised approach to automatically identify misbehaviors and improve training dataset quality. 

Unsupervised anomaly detection performs better when the anomaly ratio is low~\cite{yang2025improved,geng2025unsupervised}.
This suggests an iterative strategy: if one detection pass can partially reduce the anomaly ratio, subsequent detection becomes more accurate.
Meanwhile, a cleaner training dataset directly yields a better IL controller, which can be deployed in the real world, naturally collects more normal vision-action pairs, further reducing the anomaly ratio.
These two observations motivate our \textit{self-evolving pipeline}: unsupervised filtering 
produces a cleaner dataset, which trains a better controller, which collects cleaner 
data, which in turn enables the detector to identify subtler anomalies previously 
masked by dominant misbehaviors. This forms a virtuous cycle to improve both the controller and training dataset.

We validate our framework through real-world experiments on the Donkeycar autonomous racing platform~\cite{donkeycar}. 
For single-pass detection, our dual-encoder architecture achieves an AUC of 0.93, 
significantly outperforming unsupervised video anomaly detection baselines.
Building on this detection capability, our self-evolving pipeline converges within 
four iterations, progressively reducing the anomaly ratio from 20\% to under 5\%.
The resulting controller closely approaches the oracle controller's performance obtained from the ground-truth clean training dataset.
The main contributions of this work are threefold:
\begin{itemize}
    \item A self-evolving pipeline that iteratively improves training dataset quality and controller performance, proving essential for datasets with high anomaly ratios.
    \item A dual-encoder autoencoder that models image-action correlations for unsupervised misbehavior detection.
    \item Real-world validation of our proposed self-evolving pipeline on the Donkeycar racing platform.
\end{itemize}

\section{Related Work}
\label{sec:related}

\subsection{Imitation Learning and Data Quality}
IL has become a cornerstone methodology for autonomous driving, with approaches ranging from behavior cloning~\cite{florence2022implicit} to more sophisticated techniques like DAgger~\cite{ross2011reduction} and inverse reinforcement learning~\cite{abbeel2004apprenticeship},including recent control-theoretic formulations that recover driving behavior from traffic data~\cite{zhao2026lyapunov}. However, recent work has highlighted that data quality is often more important than algorithmic sophistication~\cite{belkhale2023data}: the authors formalized data quality through action divergence from optimal action, demonstrating that high-quality datasets dramatically improve IL performance. Building on this insight, our work develops an automated method to achieve such curation.

\subsection{Multimodal Anomaly Detection for Autonomous Driving}
Detecting anomalies arising from mismatches between visual observations and control actions in training data has received limited attention in the autonomous driving literature.
Most approaches focus on single-modality detection in video~\cite{nayak2021comprehensive} or sequential time-series data~\cite{kang-AE,gao2025network}. 
Previous work successfully identified visual-level corruptions such as raindrops and occlusions without labels~\cite{geng2025unsupervised}. 
However, it operated solely on images and could not detect behavioral anomalies where images appear normal, but actions are incorrect.
Recent work in robotics has explored confidence-based weighting of demonstrations~\cite{cao2022learning}, but these methods require clean reference data or explicit supervision. 
Our approach enables the model to learn the normal image-action driving behavior without any labels.

\subsection{Iterative Data Refinement}
The concept of iteratively improving datasets through cycles of learning and filtering has been explored in active learning~\cite{settles2009active} and curriculum learning~\cite{GOATS} contexts. 
DAgger~\cite{ross2011reduction} iteratively collects data by querying the learned policy, but assumes expert feedback is always correct. 
More recently, Bloesch et al.~\cite{bloesch2025vfo} proposed 
learning from mixed-quality demonstrations via a value function that separates expert from non-expert data.
Our self-evolving pipeline differs fundamentally: it assumes the dataset contains unknown misbehaviors and progressively filters them iteratively without requiring perfect expert labels or supervision. 

\section{Problem Formulation}
Consider an unlabeled human-collected dataset $\mathcal{D}^0= \{(\mathbf{x}_i, \mathbf{a}_i) \}_{i=1}^{N}$, where $\mathbf{x}_i \in \mathcal{X}$ is an image frame and $\mathbf{a}_i \in \mathcal{A}$ is the corresponding expert action. The dataset comprises two unknown partitions:
\begin{equation}
    \mathcal{D}^0 = \mathcal{D}_{\text{normal}} \cup \mathcal{D}_{\text{misbehavior}},
\end{equation}
where $\mathcal{D}_{\text{normal}}$ contains contextually appropriate image-action pairs, and $\mathcal{D}_{\text{misbehavior}}$ contains pairs with inappropriate actions (e.g., steering left on a straight road).

Our \textbf{overall objective} is to iteratively clean $\mathcal{D}^0$ so that a controller $\pi^k$ trained on the filtered dataset $\hat{\mathcal{D}}_{\text{normal}}^k$ at iteration $k$ closely matches the oracle controller $\pi^*$ trained on the fully clean $\mathcal{D}_{\text{normal}}$. Controller's performance is measured by cross-track error (CTE) on the racing track.

\looseness=-1
We do this iteratively over two subproblems P1 and P2:

\begin{equation*}
\resizebox{\columnwidth}{!}{$
\mathcal{D}^k
\xrightarrow{\textbf{P1: Detect}}
\hat{\mathcal{D}}_\text{normal}^k
\xrightarrow{\text{Train}}
\pi^k
\xrightarrow{\textbf{P2: Collect}}
\mathcal{D}_{\text{new}}^k
\xrightarrow{\text{Add}}
\mathcal{D}^{k+1}
$}
\end{equation*}

\noindent\textbf{P1: Unsupervised Misbehavior Detection.}
The first subproblem is to design an unsupervised detection function
\begin{equation}
    f: \mathcal{X} \times \mathcal{A} \rightarrow [0, 1],
\end{equation}
that assigns a normality score to each image-action pair without any labeled supervision. 
A threshold $\tau$ is then applied to construct the filtered dataset at iteration $k$ with a step-specific detector $f^k$:
\begin{equation}
    \hat{\mathcal{D}}_{\text{normal}}^k = \{(\mathbf{x}_i, \mathbf{a}_i) \in \mathcal{D}^k \mid f^k(\mathbf{x}_i, \mathbf{a}_i) \geq \tau\}.
\end{equation}

\noindent\textbf{P2: Iterative Collection and Refinement.}
Given the controller $\pi^k$ trained at iteration $k$ on the filtered dataset $\hat{\mathcal{D}}^k_\text{normal}$, we deploy $\pi^k$ to autonomously collect new vision-action pairs, $\mathcal{D}_{\text{new}}^k$, and augment the dataset for the next iteration:
\begin{equation}
    \mathcal{D}^{k+1} = \hat{\mathcal{D}}^k_\text{normal} \cup \mathcal{D}_{\text{new}}^k.
\end{equation}
Each cycle yields an improved detector $f^{k+1}$ and controller $\pi^{k+1}$. The pipeline terminates when the CTE improvement between consecutive iterations falls below 5\%. We evaluate the pipeline by comparing two controllers' performance:
\begin{enumerate}
    \item $\pi^*$: the oracle controller trained on the true $\mathcal{D}_{\text{normal}}$.
    \item $\pi^k$: our controller trained on the filtered dataset $\hat{\mathcal{D}}_{\text{normal}}^k$.
\end{enumerate}

\section{Self-Evolving Pipeline}
\label{sec:method}

\begin{figure*}[h]
\centering
\includegraphics[width=1\linewidth, trim=0 140 0 0, clip]{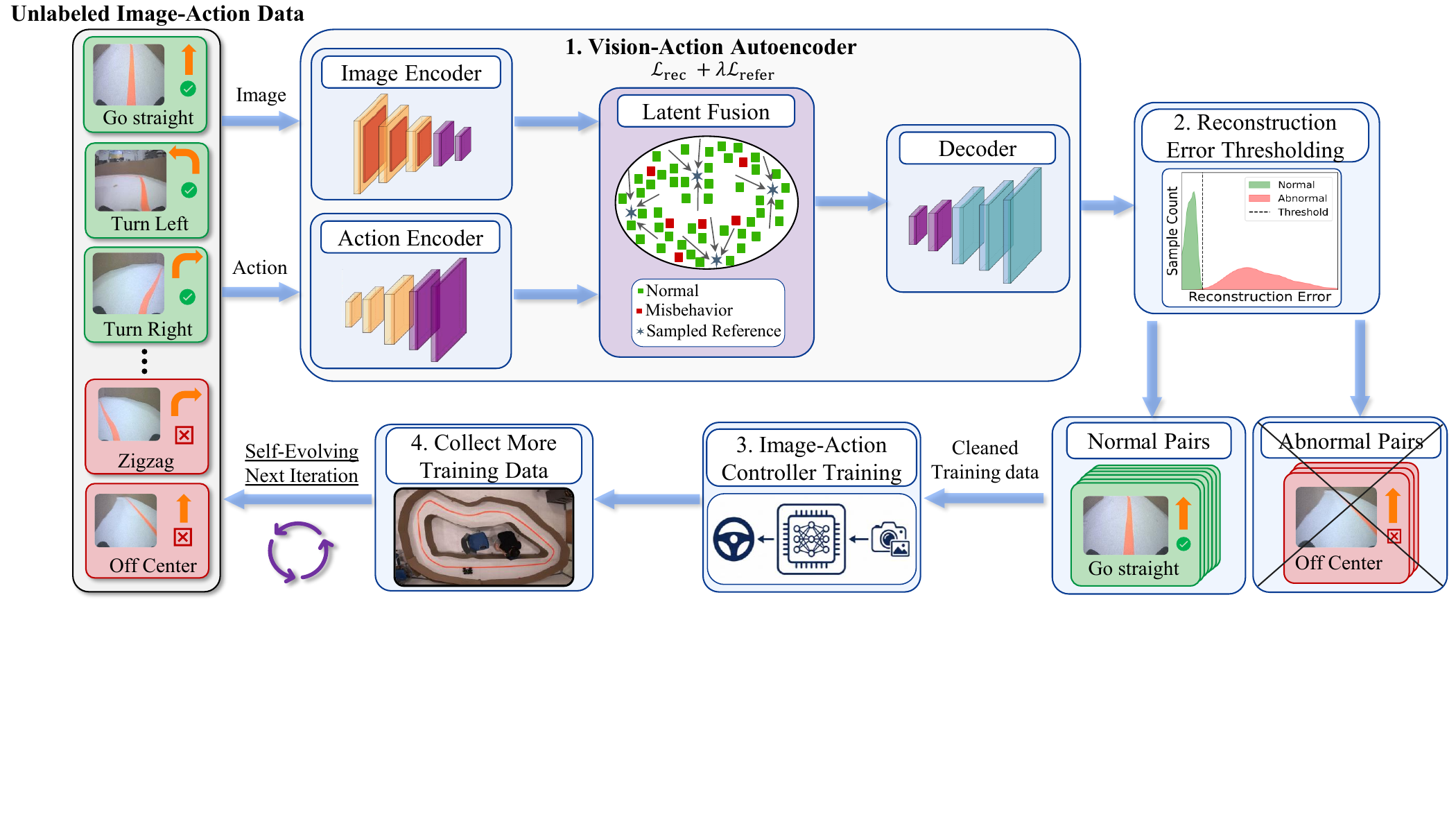}
\caption{Self-evolving pipeline to iteratively clean the vision-action training data and improve the controller's performance. }
\label{fig:pipeline_overview}
\end{figure*}

This section presents our self-evolving pipeline for improving imitation learning through iterative vision-action anomaly detection and training data augmentation, as shown in Fig.~\ref{fig:pipeline_overview}. 
We begin with a pipeline overview, then detail each component: the unsupervised reconstruction-based detection, thresholding, the imitation learning controller training, and the iterative IL training data collection.

The self-evolving pipeline addresses a fundamental challenge: when human collects a vision-action training dataset for IL, this dataset inevitably contains behavioral anomalies from mistakes or inattention. 
We iteratively purify this corrupted training data through unsupervised anomaly detection and collect more data from the controller.
Starting with an initial training dataset $\mathcal{D}^0$ collected by human drivers (containing unknown normal and misbehavior pairs), each iteration proceeds through four phases:

\begin{itemize}
    \item \textbf{Phase 1: Detect Anomalies.} Train our designed autoencoder on the unlabeled IL training dataset, creating a reconstruction gap between normal and anomalous vision-action pairs.
    
    \item \textbf{Phase 2: Filter Training Data.} Thresholding on the reconstruction quality to remove misbehavior.
    
    \item \textbf{Phase 3: Train Controller.} Train a controller on the cleaned dataset to learn the driver's behavior.

    \item \textbf{Phase 4: Collect Data Autonomously.} Deploy the trained controller into the real world to collect new vision-action pairs, augmenting the training data for the next iteration.
    
\end{itemize}

\subsection{Unsupervised Vision-Action Anomaly Detection}

We design a dual-encoder autoencoder that detects behavioral anomalies through joint vision-action reconstruction. 
Unlike visual anomaly detection, which trains on images only, behavioral anomalies require understanding the relationship between visual context and human action.

\subsubsection{Network Architecture}

Our architecture consists of two encoders and one decoder. 
The image encoder $e_{\text{img}}$ maps an image into a low-dimensional latent vector. 
The action encoder $e_{\text{act}}$ maps the action into the same dimensional latent vector. 
The image decoder $d$ reconstructs the image from the fused latent 
representation.
We average these two latents:

\begin{equation}
\mathbf{h}_i= \frac{e_{\text{img}}(\mathbf{x}_i) + e_{\text{act}}(\mathbf{a}_i)}{2}, 
\quad \mathbf{x}_i' = d(\mathbf{h}_i)
\label{eq:fusion}
\end{equation}

\subsubsection{Loss Function Design}

The autoencoder is trained using a combined loss function that combines reconstruction loss with a latent reference loss inspired by this work~\cite{geng2025unsupervised}:
\begin{equation}
\mathcal{L} = \mathcal{L}_{\text{rec}} + \lambda \mathcal{L}_{\text{refer}},
\label{eq:total_loss}
\end{equation}
where $\lambda$ balances the two objectives.

\noindent
\textbf{Reconstruction Loss:}
Given the training dataset $\mathcal{D}^k= \{(\mathbf{x}_i, \mathbf{a}_i) \}_{i=1}^{N_k}$ at iteration $k$, the reconstruction loss measures pixel-wise mean squared error (MSE) between the original image $\mathbf{x}_i$ and its reconstruction $\mathbf{x}'_i$:
\begin{equation}
\mathcal{L}_{\text{rec}} = \frac{1}{N_k} \sum_{i=1}^{N_k} \|\mathbf{x}_i - \mathbf{x}'_i\|_2^2
\label{eq:rec_loss}
\end{equation}
This standard loss encourages the network to accurately reconstruct images from the fused latent representations.

\noindent
\textbf{Latent Reference Loss:} Only the reconstruction loss will learn to reconstruct both normal and abnormal accurately, affecting the detection.
To mitigate the accurate reconstruction of the anomalies, we introduce our novel latent reference loss. 
Before training, we randomly sample $M < N^k$ pairs from the training dataset $\mathcal{D}^k$  as a reference set $\mathcal{D}_{\text{refer}} = \{(\mathbf{x}_j^r, \mathbf{a}_j^r)\}_{j=1}^M$. These reference pairs are encoded into latent space to create a reference latent set $\mathcal{H}_{\text{refer}} = \{\mathbf{h}_1^r, \ldots, \mathbf{h}_M^r \}$, where $\mathbf{h}_j^r = (e_{\text{img}}(\mathbf{x}_j^r) + e_{\text{act}}(\mathbf{a}_j^r))/2$.

For each vision-action pair $(\mathbf{x}_i, \mathbf{a}_i)$ in the training dataset
$\mathcal{D}^k = \{(\mathbf{x}_i, \mathbf{a}_i)\}_{i=1}^{N_k}$, we first compute
its fused average latent vector $\mathbf{h}_i$ in Eq.~\ref{eq:fusion}. We then find its
nearest neighbor in the reference latent set $\mathcal{H}_{\text{refer}}$:
\begin{equation}
\mathbf{h}_i^{\text{near}} = \arg\min_{\mathbf{h}_j^r \in \mathcal{H}_{\text{refer}}} \|\mathbf{h}_i - \mathbf{h}_j^r\|_2
\label{eq:nearest}
\end{equation}

The latent reference loss $\mathcal{L}_\text{refer}$ then penalizes deviation from this nearest reference. Specifically, $\mathcal{L}_\text{refer}$ is defined as the MSE between the latent representation $\mathbf{h}_i$ of the $i$-th image-action pair
and its nearest latent representation selected from the
reference latent set $\mathcal{H}_{\text{refer}}$,
\begin{equation}
\mathcal{L}_{\text{refer}} = \frac{1}{N_k} \sum_{i=1}^{N_k} \|\mathbf{h}_i - \mathbf{h}_i^{\text{near}}\|_2^2
\label{eq:ref_loss}
\end{equation}

\begin{figure}[h]
\centering
\includegraphics[width=\linewidth]{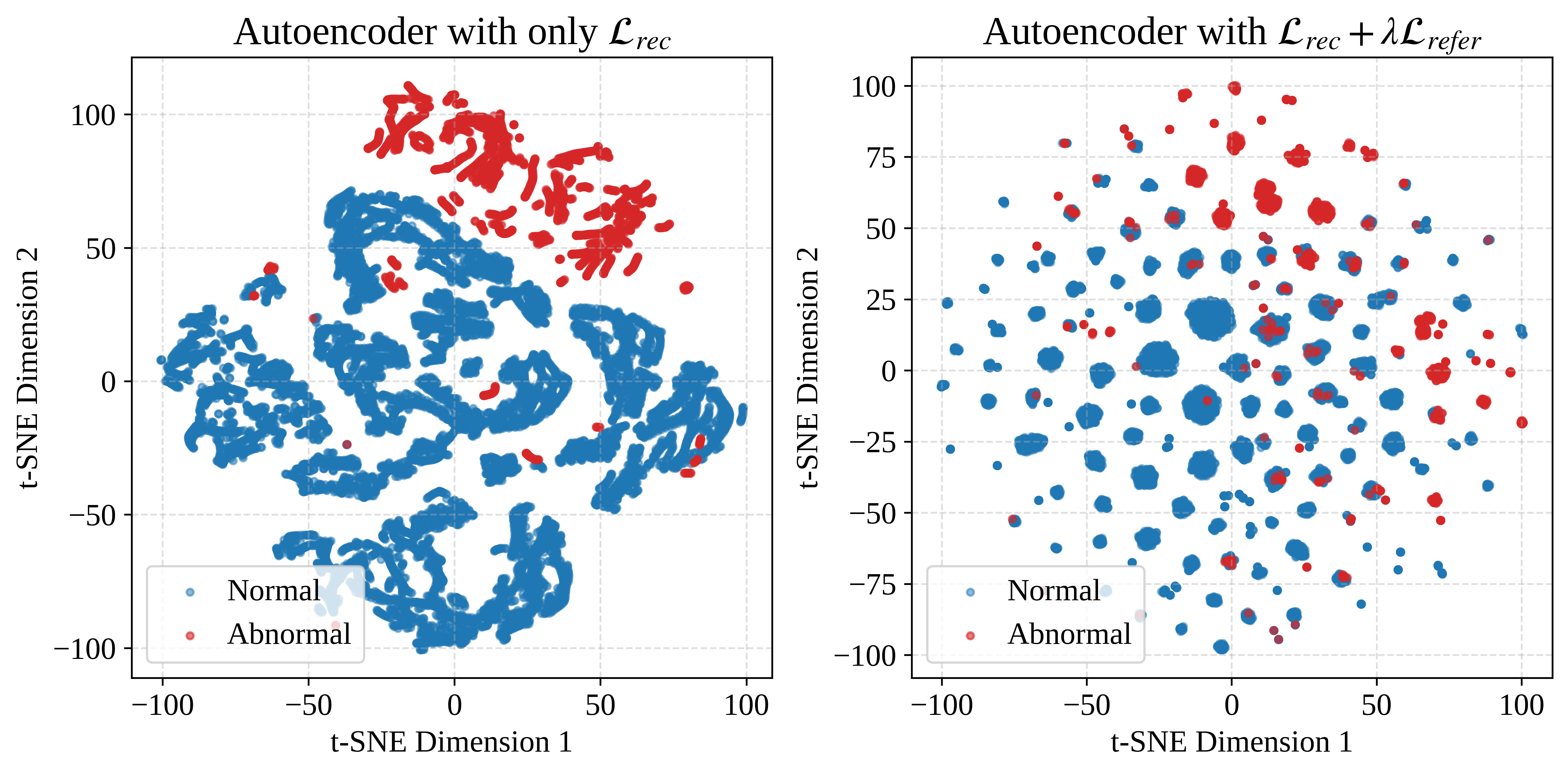}
\caption{t-SNE visualization of latent space before and after the latent reference loss $\mathcal{L}_\text{refer}$ on initial training data $\mathcal{D}^0$. }
\label{fig:tsne}
\end{figure}

\noindent
\textbf{Loss Function Explanation:} 
We demonstrate the effect of latent reference loss $\mathcal{L}_\text{refer}$ with t-Distributed Stochastic Neighbor Embedding (t-SNE~\cite{tSNE-original}), as shown in Fig.~\ref{fig:tsne}.
With reconstruction loss alone (left), the latent space is dominated by spread-out manifolds of normal pairs, while abnormal pairs form a separated cluster.
That's because normal and abnormal pairs are inherently different in nature.
The reconstruction loss encourages the autoencoder to minimize reconstruction error for all pairs, leading to accurate reconstructions of both normal and anomalous pairs.

With the latent reference loss (right), the autoencoder is encouraged to pull all
pairs toward the set of reference points, compressing the latent space into
multiple clusters. 
This loss breaks the distribution of both normal and abnormal pairs in the latent space, but affects the anomalies more than the normal pairs.
Normal pairs latent are more likely pulled tightly into these normal clusters and can still be reconstructed accurately. However, abnormal pairs are pulled towards the nearest normal reference latent, gradually placing them far from the previous latent positions for accurate reconstruction.
This creates a clear reconstruction gap: normal pairs are reconstructed well, while
abnormal pairs are not. We exploit this gap for unsupervised anomaly detection by
thresholding on reconstruction quality.

\subsection{Thresholding for Anomaly Detection}
After training the autoencoder, we quantify reconstruction quality 
using the \textit{Pearson Correlation Coefficient (PCC)}~\cite{PCC-time-series} between the original image 
$\mathbf{x}_i$ and its reconstruction $\mathbf{x}'_i$:
\begin{equation}
r_i = \frac{(\mathbf{x}'_i - \bar{\mathbf{x}}'_i)^\top(\mathbf{x}_i - \bar{\mathbf{x}}_i)}
{\|\mathbf{x}'_i - \bar{\mathbf{x}}'_i\|_2 \|\mathbf{x}_i - \bar{\mathbf{x}}_i\|_2},
\label{eq:pcc}
\end{equation}
where $\bar{\mathbf{x}}_i$ and $\bar{\mathbf{x}}'_i$ are the mean pixel values of
the original and reconstructed images, respectively. Unlike MSE, which measures
absolute pixel-wise differences, PCC captures structural similarity, making it more
robust for anomaly detection.

We then classify each pair as an anomaly if its PCC score falls below a threshold
$\tau$ , defined as:
\begin{equation}
     \tau = \mu_r - \sigma_r
    \label{eq:threshold}
\end{equation}
where $\mu_r$ and $\sigma_r$ are the mean and standard deviation of the PCC scores
across the entire dataset. 
Pairs with high PCC ($r_i \geq \tau$) are retained to form cleaned training dataset. 

\subsection{Imitation Learning Controller}
The IL controller follows the PilotNet architecture~\cite{pilotnet},
a CNN that directly maps an image to a action
$\pi: \mathcal{X} \to \mathcal{A}$. 
At iteration $k$, the controller $\pi_k$ is trained on the cleaned 
dataset $\hat{\mathcal{D}}^k_\text{normal} = \{(\mathbf{x}_i, \mathbf{a}_i)\}_{i=1}^{N_k}$ by minimizing the mean squared error between predicted and expert control actions:
\begin{equation}
\mathcal{L}_{\text{controller}} = \frac{1}{N_k} \sum_{i = 1}^{N_k}  \|\mathbf{a}_i - \pi_k(\mathbf{x}_i) \|^2_2
\label{eq:il_loss}
\end{equation}
As the quality of cleaned dataset improves across iterations, the controller 
learns progressively better driving policies. 

\subsection{Convergence of the Self-Evolving Pipeline}
The pipeline iterates until the controller's CTE improvement 
between consecutive iterations falls below 5\%. 
The relative CTE improvement at iteration $k$ is computed as:
\begin{equation}
    \Delta_k = \frac{\text{CTE}(\pi^{k-1}) - \text{CTE}(\pi^{k})}{\text{CTE}(\pi^{k-1})}.
\end{equation}
If $\Delta_k \geq 5\%$, the controller $\pi^k$ is deployed 
to collect $\mathcal{D}^k_{\text{new}}$ for next iteration; otherwise, the pipeline terminates. 
This criterion captures when the training dataset is sufficiently clean: further iterations yield no meaningful controller improvement, and remaining anomalies become too subtle to detect. 
The overall pipeline flow is described in Algorithm~\ref{alg:self_evolving}.

\smallskip
\noindent

\begin{algorithm}
\caption{Self-Evolving Imitation Learning Pipeline}
\label{alg:self_evolving}
\begin{algorithmic}[1]
\Require Initial human-collected dataset $\mathcal{D}^0$, iterations $K$
\Ensure Final controller $\pi_K$
\For{$k = 1$ to $K$}
    \State Train autoencoder $f^{k-1}$ on $\mathcal{D}^{k-1}$ with $\mathcal{L}_{\text{rec}} + \lambda \mathcal{L}_{\text{refer}}$
    \State Compute PCC scores: $\{r_i\}$ for all $(\mathbf{x}_i, \mathbf{a}_i) \in \mathcal{D}^{k-1}$
    \State Set threshold: $\tau = \mu_r - \sigma_r$
    \State Filter dataset: $\hat{\mathcal{D}}^k_\text{normal} = \{(\mathbf{x}_i, \mathbf{a}_i) \in \mathcal{D}^{k-1} \mid r_i \geq \tau \}$
    \State Train controller $\pi_k$ on $\hat{\mathcal{D}}^k_\text{normal}$ 

    \If{ $ \frac{\text{CTE}(\pi^{k-1}) - \text{CTE}(\pi^{k})}{\text{CTE}(\pi^{k-1})} \leq 5\%$}
        \State \textbf{break} \Comment{Convergence reached}
    \Else
    \State Deploy $\pi_k$ to collect new training data: $\mathcal{D}_{\text{new}}$
    \State Aggregate datasets: $\mathcal{D}^k = \hat{\mathcal{D}}_\text{normal}^k \cup \mathcal{D}_{\text{new}}$
    \EndIf
\EndFor
\State \Return $\pi_K$
\end{algorithmic}
\end{algorithm}

\section{Experimental Setup}
\label{sec:experiments}

We experiment with the realistic DonkeyCar autonomous racing platform~\cite{li2024autonomous}, a widely-used testbed that replicates real-world driving challenges in a controlled environment.
This section describes our hardware platform, dataset collection, implementation details, and evaluation methodology.

\subsection{Hardware Platform}
\looseness=-1
Our experimental vehicle employs a Jetson Orin NX\textcopyright~as the onboard computer. The AI performance of the unit is up to 100~TOPS, making it sufficient to evaluate CNN pixel-to-action controllers. The vehicle is equipped with a front-facing RGB camera whose resolution was set to $224\times224$ throughout the experiment.Concretely, each state $\mathbf{x}_i \in \mathcal{X}$ is the $224\times224$ RGB front-camera image, and each action $\mathbf{a}_i \in \mathcal{A}$ is the continuous steering command in $[-1,1]$ (throttle held constant); the controller learns the mapping $\pi: \mathbf{x}_i \mapsto \mathbf{a}_i$. We built an oval circuit track (approximately 4$\times$2 meters) with a clearly marked centerline (shown in orange in Fig.~\ref{fig:CTE}). We mounted an overhead depth camera (Zed Camera\textcopyright) with 2K resolution above the track to capture the vehicle's position to calculate the cross-track error.

\subsection{Misbehavior Dataset Collection}

Our datasets contain two categories of misbehavior:

\begin{enumerate}
    \item \textbf{Zigzagging:} The human driver deliberately steers the car in a zigzagging pattern across multiple laps. Since the car still navigates the track, this category may contain some normal driving behaviors mixed with 
    systematic deviations, making it a more challenging anomaly type for detection.

    \item \textbf{Erratic Actions:} The driver applies incorrect actions in short moments, such as turning left on a straight road. 
    Unlike zigzagging, they are temporal and isolated anomalies where nearly all collected pairs are misbehaviors with clear vision-action mismatches.
\end{enumerate}

\begin{figure}[ht]
    \centering
    \label{fig:example-misbehavior}
    \begin{subfigure}{\linewidth}
        \includegraphics{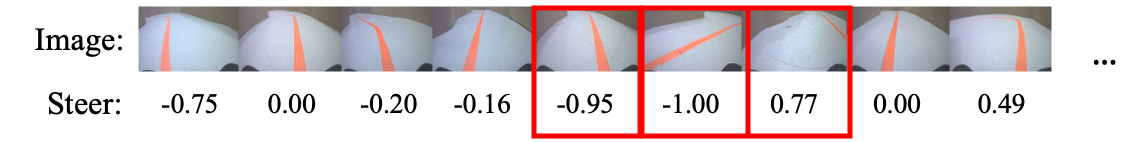}
        \vspace{-6mm}
        \caption{Original IL training data with anomalies; Red frames indicate inappropriate pairs (negative: turn left; positive: turn right). 
        \vspace{2mm}
        }
        \label{fig:dataset_samples}
    \end{subfigure}
    \begin{subfigure}{\linewidth}
        \includegraphics{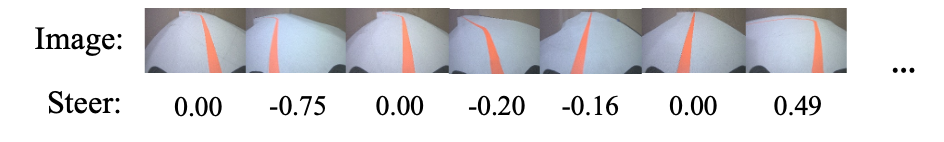}
        \vspace{-2mm}
        \caption{Cleaned IL training data after misbehavior detection.}
        \label{fig:cleaned_samples}
    \end{subfigure}
    
    \caption{Examples of vision-action data for imitation learning.}
    \label{fig:dataset_comparison}
\end{figure}

We collected 10,000 normal vision-action pairs, 1,000 zigzag actions, and 1,000 erratic actions.
Ground-truth labels of normal and misbehavior pairs are designed for evaluation purposes only and are never used during training or detection. We demonstrate examples of normal and abnormal vision-action pairs in Fig.~\ref{fig:dataset_samples} and~\ref{fig:cleaned_samples}.

\subsection{Dual-encoder CAE and IL Controller Implementation}
The dual-encoder architecture consists of an image encoder (CNN), an action encoder (MLP), 
and an image decoder (transposed CNN), with latent vectors fused via element-wise averaging before reconstruction. 
The IL controller is a CNN-based PilotNet~\cite{pilotnet} architecture with three convolutional layers, followed by 
fully connected layers and a $\tanh$ activation to output continuous steering 
commands in $[-1, 1]$. Full details are provided in Table~\ref{tab:cae_cnn_structure}.

Both models are trained using the Adam optimizer. Our dual-encoder architecture with $\lambda = 1$ uses a learning rate of $5\times10^{-4}$, batch size of 256, and is trained for 100 epochs. The IL controller uses a learning rate of $5\times10^{-5}$, a batch size of 512, and is trained for 100 epochs at each iteration. Controller and autoencoder training are conducted on an NVIDIA H200\textcopyright~GPU, and the trained controller is deployed on a Jetson Orin NX\textcopyright~for autonomous driving. At the first iteration, the controller is trained on 12{,}000 state-image pairs. During each iteration, 1,000 new image-action pairs are collected by the controller and integrated into the training set for iterative cleaning.

\begin{table}[htbp]
    \centering
    \footnotesize 
    \caption{Architecture of the Dual-Encoder Autoencoder.}
    \vspace{-1mm}
    \begin{tabular}{|l|c|c|c|c|}
        \hline
        \textbf{Component} & \textbf{Layer} & \textbf{Channels / Neurons} & \textbf{Kern.} & \textbf{Act. Fn.} \\
        \hline
        \multirow{4}{*}{Image Enc.} 
        & Conv1  & $3 \rightarrow 16$  & 3$\times$3 & ReLU \\
        & Conv2  & $16 \rightarrow 32$ & 3$\times$3 & ReLU \\
        & Conv3  & $32 \rightarrow 64$ & 3$\times$3 & ReLU \\
        & FC     & $32256 \rightarrow 256$ & - & ReLU \\
        \hline
        \multirow{3}{*}{Action Enc.} 
        & FC1    & $1 \rightarrow 64$  & - & ReLU \\
        & FC2    & $64 \rightarrow 128$ & - & ReLU \\
        & FC3    & $128 \rightarrow 256$ & - & ReLU \\
        \hline
        \multirow{4}{*}{Decoder} 
        & FC     & $256 \rightarrow 32256$ & - & ReLU \\
        & Deconv1 & $64 \rightarrow 32$ & 3$\times$3 & ReLU \\
        & Deconv2 & $32 \rightarrow 16$ & 3$\times$3 & ReLU \\
        & Deconv3 & $16 \rightarrow 3$  & 3$\times$3 & Sigmoid \\
        \hline
    \end{tabular}
    \label{tab:cae_cnn_structure}
\end{table}
\smallskip
\noindent

\subsection{Evaluation Metric}
The task performance metric is the \textit{cross-track error} (CTE), which measures the 
distance between the car and the track centerline. The overhead ZED camera 
captures a top-down view of the entire track, and a green marker affixed to the 
top of the car is used for estimating the precise position. The controller drives the car 
autonomously for multiple laps while the overhead camera records its trajectory.

\begin{figure}[htbp]
    \centering
    \includegraphics[width=0.7\linewidth]{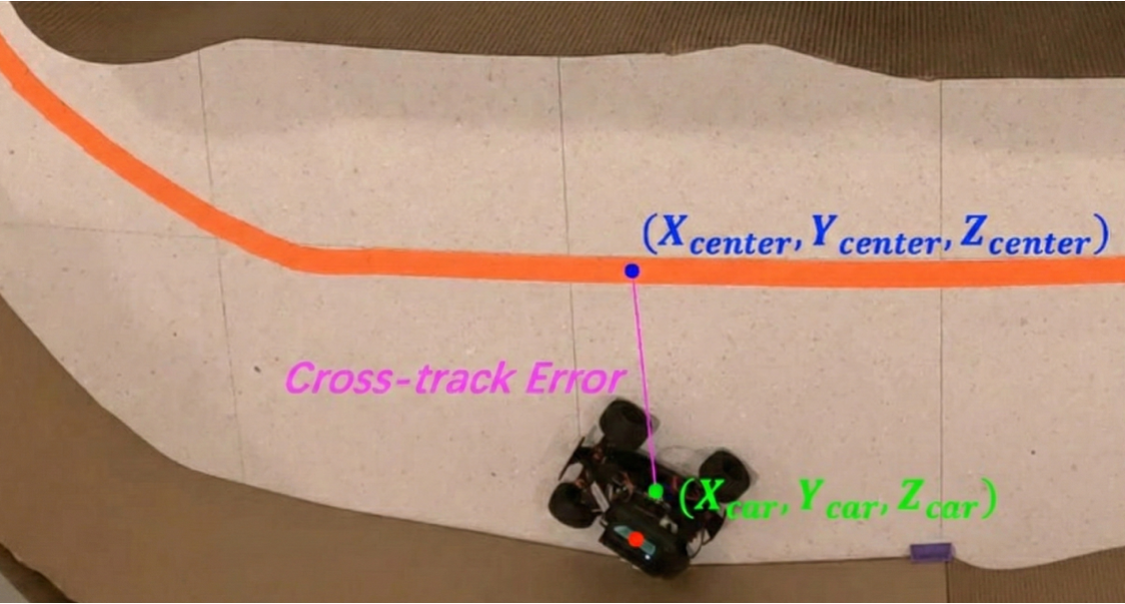} 
    \caption{Demonstration of cross-track error calculation.}
    \label{fig:CTE}
\end{figure}

We extract reference waypoints along the track centerline. The ZED SDK\textcopyright~provides intrinsic parameters directly, and we apply SVD to compute the 
transformation from camera coordinates to world coordinates. For each frame, we perform the following steps:
\begin{itemize}
    \item Detect the green marker position in the image and transform its 
    3D coordinates to the ground plane to obtain the car's world position 
    $(X_{\text{car}}, Y_{\text{car}}, Z_{\text{car}})$.
    \item Locate the nearest centerline waypoint 
    $(X_{\text{center}}, Y_{\text{center}}, Z_{\text{center}})$ to the car's 
    ground position.
    \item Compute the CTE as the Euclidean distance between the car position 
    and the nearest centerline waypoint, as illustrated in Fig.~\ref{fig:CTE}.
\end{itemize}

\subsection{Compared Baselines and Ablation Study}
We compare our pipeline with the
state-of-the-art in unsupervised video anomaly detection
GCL~\cite{gcl-generative-baseline} with the same structure and hyperparameters.
We also conducted an ablation study with just the reconstruction loss and different latent fusing strategies.

\section{Results and Discussion}
In this section, we first conduct an ablation study to identify the optimal latent fusion policy. We then compare our method against a state-of-the-art unsupervised video anomaly detection baseline and an autoencoder without the latent reference loss.
Finally, we evaluate the full self-evolving pipeline, illustrating how iterative refinement creates a virtuous cycle that bridges the performance gap between a controller trained on heavily corrupted dataset and an oracle-level controller without any human intervention.

\subsection{Latent Fusion Policy Comparison}
We compare 4 policies to identify the optimal strategy for fusing image and action in the shared latent space. 
The first three policies use a single image encoder and inject the original action into the image latent vector in different ways:
\begin{itemize}
    \item \textit{Action-Add}: injects the action via element-wise addition to the image latent vector.
    \item \textit{Action-Product}: injects the action via element-wise multiplication with the image latent vector.
    \item \textit{Action-Concat}: injects the action by appending it to the image latent vector.
\end{itemize}
In contrast, our \textit{Dual Encoder} encodes image and action through two independent encoders and averages their latent vectors. 
All four policies are trained with the same loss $\mathcal{L}_\text{rec} + \lambda \mathcal{L}_\text{refer}$ ($\lambda = 1$) on initial unlabeled training dataset.

\begin{table}[h]
    \centering
    \caption{Detection performance across different latent fusion strategies ($\uparrow$).}
    \label{tab:fusion_comparison}
    \begin{tabular}{lcccc}
        \toprule
        \textbf{Method} & \textbf{AUC} & \textbf{Precision} & \textbf{Recall} & \textbf{F1 Score} \\
        \midrule
        Action-Concat & 0.930 & 0.715 & 0.759 & 0.737 \\
        Action-Product & 0.836 & 0.415 & 0.754 & 0.535 \\
        Action-Add     & 0.926 & 0.721 & 0.778 & 0.748 \\
        \textbf{Dual Encoder (ours)} & \textbf{0.935} & \textbf{0.737} & \textbf{0.784} & \textbf{0.759} \\
        \bottomrule
    \end{tabular}
\end{table}

Three of the four policies achieve robust unsupervised detection with AUC around $0.93$, as shown in Table~\ref{tab:fusion_comparison}.
This demonstrates that our latent reference loss is robust to the choice of fusion strategy.
Action-Product performs worst with AUC $= 0.836$; we interpret this as multiplicative scaling destabilizes the image latent space too much. 
Among the remaining policies, the Dual Encoder achieves the best performance across all
metrics (AUC $= 0.935$, F1 $= 0.759$). 
Two independent encoders give the model more flexibility to capture how the two modalities relate to each other, rather than forcing the action to conform to the image's representation.
We therefore adopt the Dual Encoder architecture for the full self-evolving pipeline.

\begin{figure}[H]
    \centering
    \includegraphics[width=0.95\linewidth]{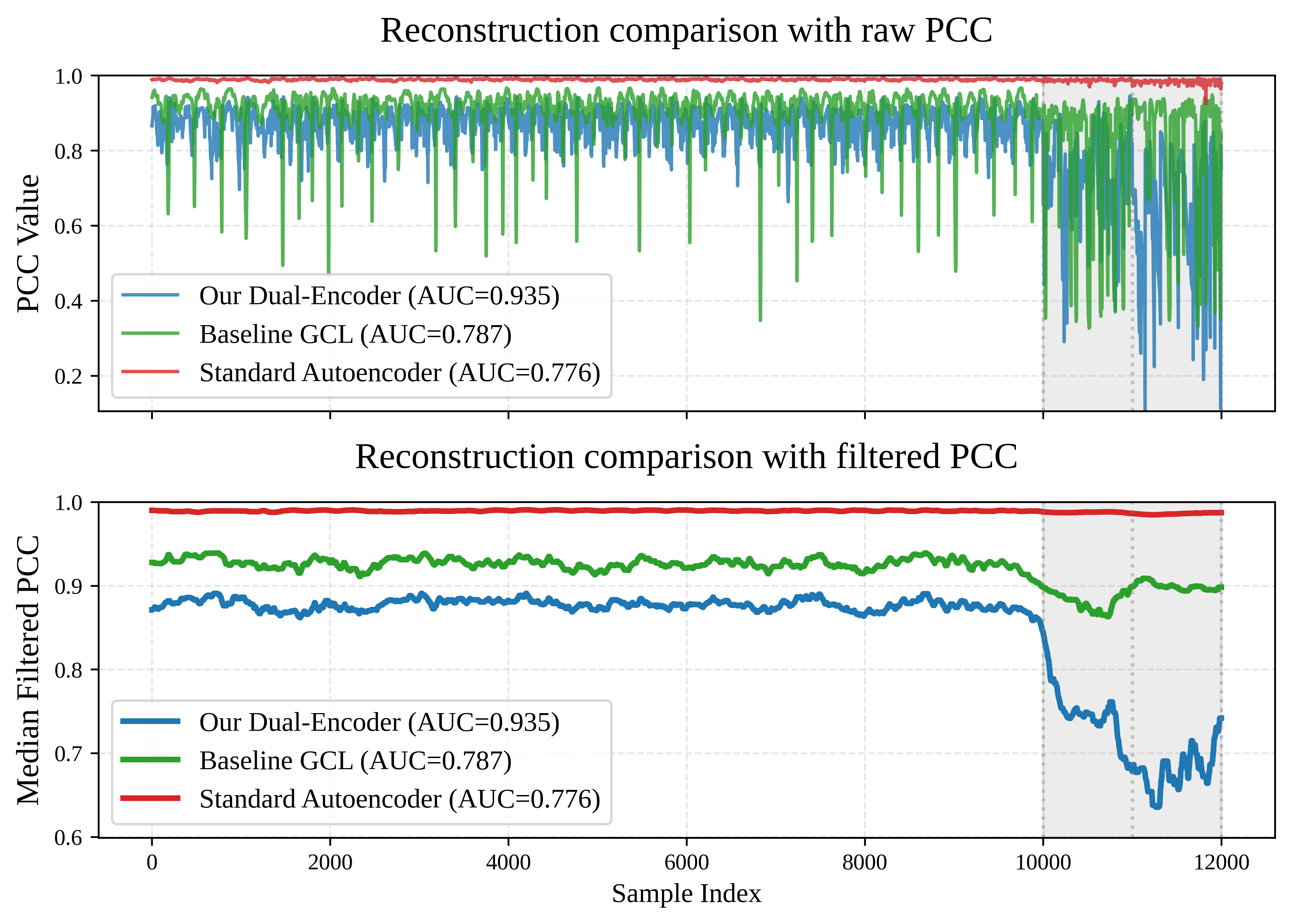}
    \caption{Unsupervised detection comparison at the first iteration: our dual-encoder method, GCL (SOTA), and a standard autoencoder with only reconstruction loss. For visualization, 2000 anomalies are placed at the end in the gray area.}
    \label{fig:Baselines}
\end{figure}

\subsection{Baseline Comparison on Single-Pass Detection}
Our dual encoder also demonstrates the best detection performance after comparison with the SOTA unsupervised video anomaly detection, GCL~\cite{gcl-generative-baseline}, a generative cooperative learning approach for unsupervised video anomaly detection and 
a standard dual-encoder without the latent reference loss.
As shown in Fig.~\ref{fig:Baselines},our approach achieves the highest AUC of $0.935$ on the single-pass detection of initial training data $\mathcal{D}^0$, outperforming all baselines.
The image-only unsupervised GCL does not explicitly model the relationship between vision and actions, evidently limiting its effectiveness for behavioral anomaly detection.
The standard dual-encoder without the latent reference loss reconstructs both normal and anomalous pairs accurately; the weaker separation between normal and anomalous reconstruction quality makes it harder to identify a reliable detection threshold.
Our combined dual-encoder architecture with latent reference loss addresses all of these limitations, demonstrating that joint multi-modal modeling with appropriate latent regularization
is successful for unsupervised behavioral anomaly detection.

\subsection{Self-Evolving Pipeline Performance}

Our self-evolving pipeline progressively reduces the anomaly ratio and improves controller performance across four iterations without any human intervention.
We evaluate our pipeline iteratively, starting with the initial training dataset $\mathcal{D}^0$, $10{,}000$ normal pairs, and $2{,}000$ anomalous pairs (anomaly ratio 20\%). 
After each iteration, the trained controller is deployed onto the real track to collect an additional 
$1{,}000$ image-action pairs.
The unsupervised misbehavior detector then removes the corresponding abnormal vision-action pairs from the total training dataset.

\begin{figure}
    \centering
\includegraphics[width=\linewidth]{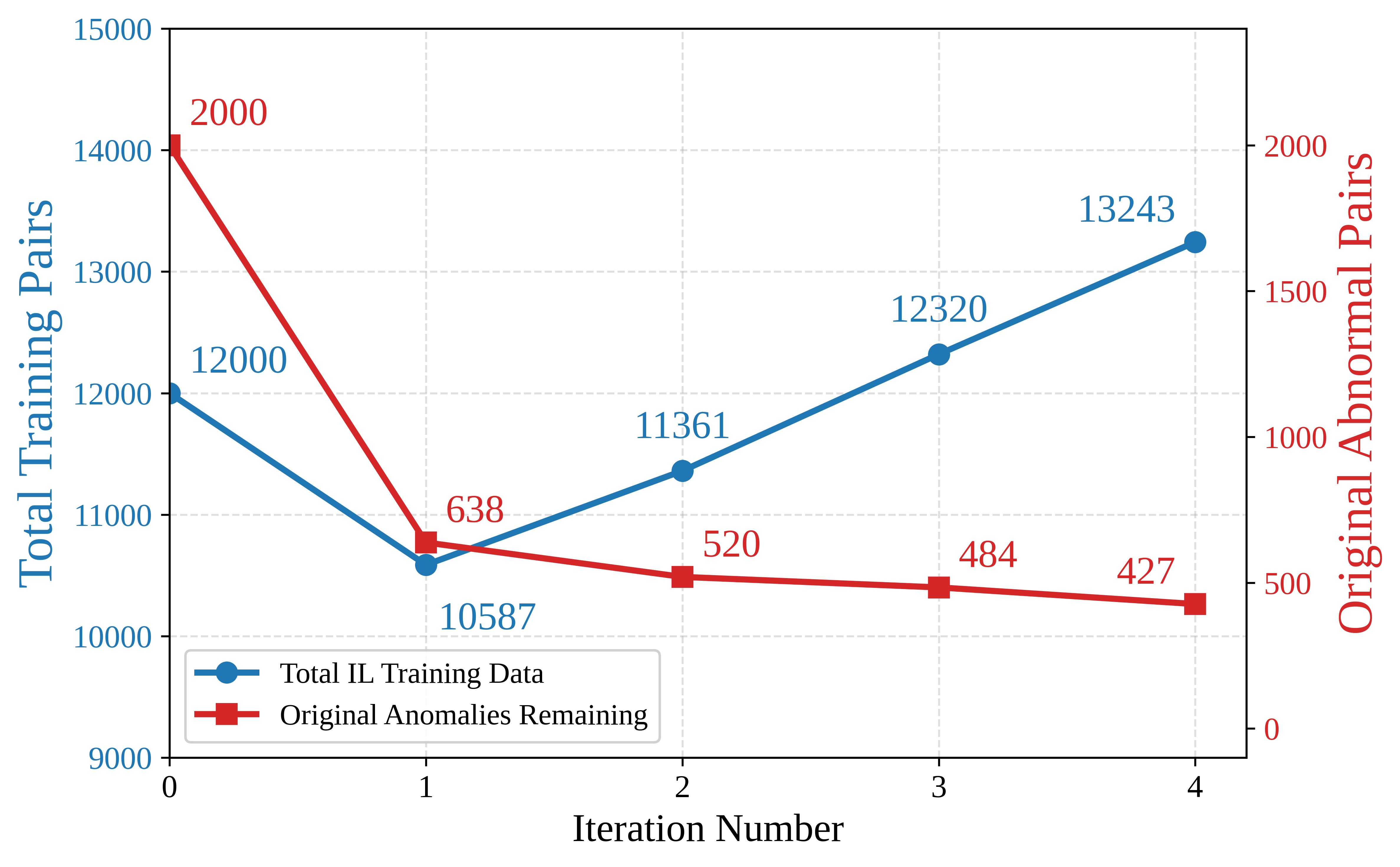}
    \caption{Imitation learning training dataset evolution across 4 iterations. The final iteration achieves an anomaly ratio of 3.2\% ($427/13243$).}
    \label{fig:ratio_data_evolution}
\end{figure}

\begin{figure}
    \centering
    \includegraphics{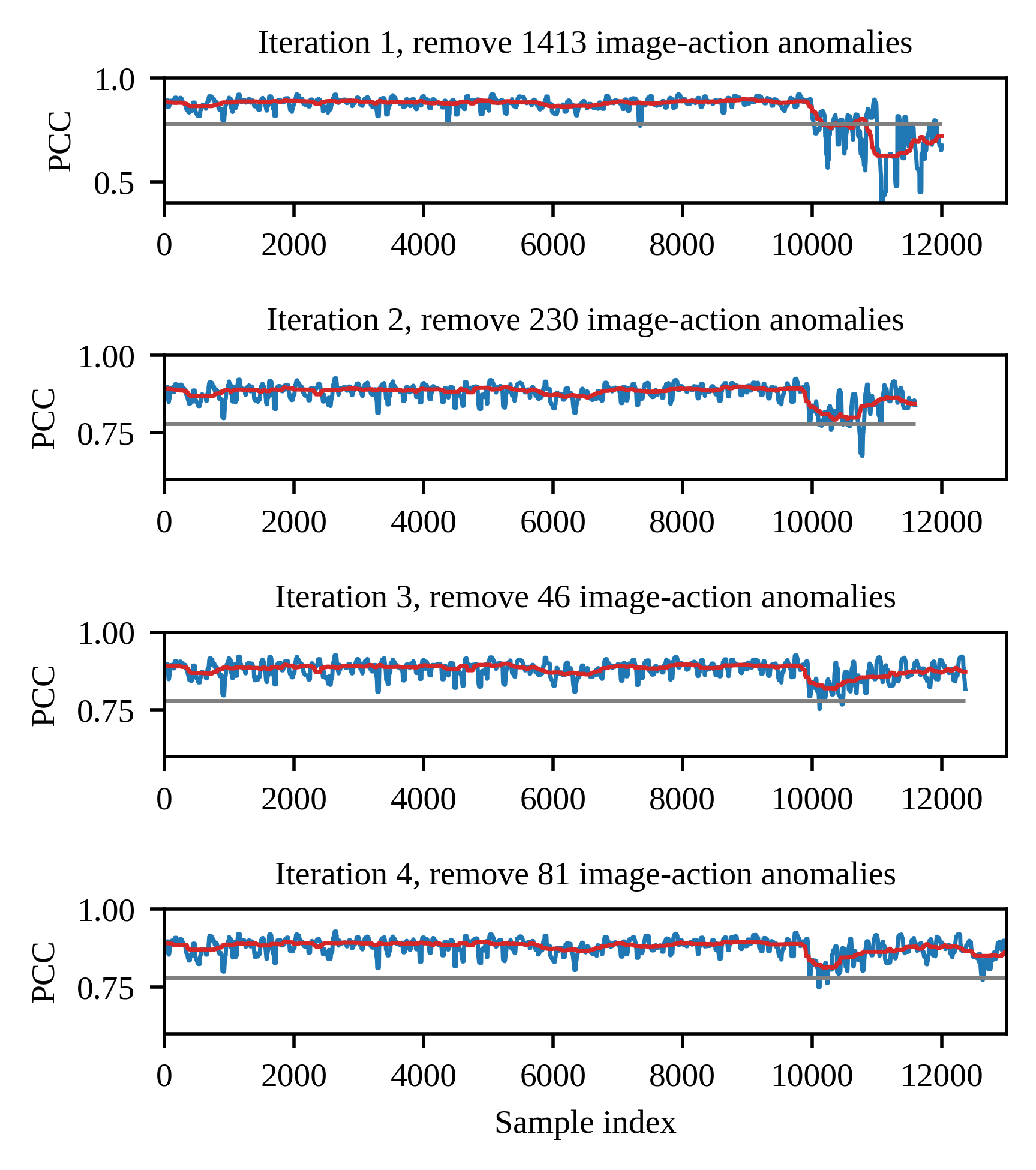}
    \caption{PCC stability improvement during iterative anomaly removal. Blue: raw PCC values; Green: median filtered PCC with window size 50; Gray: Threshold. With each iteration, the training dataset grows cumulatively while the number of identified anomalies progressively diminishes}
    \label{fig:pcc_iteration}
\end{figure}

Our controller's performance improves iteratively as the anomaly ratio decreases and normal driving data accumulates.
Fig.~\ref{fig:ratio_data_evolution} shows the training dataset evolution across iterations: 
the number of remaining anomalies drops from $2{,}000$ to $427$, while the total training data grows from $12{,}000$ to $13{,}243$ as the controller collects increasingly normal driving behaviors. Fig.~\ref{fig:pcc_iteration} confirms this trend, as the PCC scores become progressively flatter, naturally reducing the number of anomalies removed at each iteration.
The PCC values at each iteration indicate that normal image-action pairs increasingly dominate the dataset and anomalies become subtler and fewer.  
Even though a small subset of inappropriate behaviors remains, they are exceptionally subtle with the control actions that are nearly indistinguishable from normal driving patterns.

As the anomaly ratio decreases, the controller's CTE improves correspondingly across all four iterations, as shown in Table~\ref{tab:cte_iter}.
Our mean CTE drops from $0.12$\,m on the unfiltered training dataset to $0.053$\,m at convergence, closely approaching the oracle controller's performance $0.049$\,m.
Simultaneously, the standard deviation falls from $0.130$\,m to $0.039$\,m, reflecting a progressively more stable driving policy after four iterations.
In contrast, baseline GCL fails to improve consistently, and its CTE diverges in later iterations.
This image-only detector cannot distinguish behavioral anomalies from 
normal pairs effectively.
As a result, the controller collects increasing misbehaviors that further corrupt the training dataset and raise the anomaly ratio.
We also test the no-cleaning strategy that only collects more training data from controller without unsupervised cleaning.
The no-cleaning baseline shows minor improvement over iterations since each deployment naturally collects some normal driving behaviors.
However, without anomaly filtering, the persistent misbehaviors in the training dataset prevent it from converging toward oracle-level performance.

\begin{table}[h]
    \centering
    \caption{Controller's iterative performance comparison, measured by mean $\mu$ and standard deviation $\sigma$ of CTE ($\downarrow$)}
    \label{tab:cte_iter}
    \resizebox{\columnwidth}{!}{%
    \begin{tabular}{lcccccc}
        \toprule
        \multirow{2}{*}{\textbf{Iteration}} 
        & \multicolumn{2}{c}{\textbf{Ours}} 
        & \multicolumn{2}{c}{\textbf{GCL}} 
        & \multicolumn{2}{c}{\textbf{No Cleaning}} \\
        \cmidrule(lr){2-3} \cmidrule(lr){4-5} \cmidrule(lr){6-7}
        & $\mu$(m) & $\sigma$(m) 
        & $\mu$(m) & $\sigma$(m) 
        & $\mu$(m) & $\sigma$(m)  \\
        \midrule
        Iter.\ 0  & 0.120 & 0.130 & 0.120 & 0.130 & 0.120 & 0.130 \\
        Iter.\ 1  & 0.065 & 0.059 & 0.137  & 0.156    &  0.131   & 0.112     \\
        Iter.\ 2  & 0.060 & 0.048 & 0.113  &  0.122    &   0.112  & 0.091    \\
        Iter.\ 3  & 0.055 & 0.043 & 0.143  &  0.181   &  0.093  & 0.079  \\
        Iter.\ 4  & \textbf{0.053} & \textbf{0.039} & 0.147 & 0.214 & 0.086 & 0.071 \\
        \midrule
        Oracle    & \multicolumn{6}{c}{$\mu = \textbf{0.049}$, $\sigma = \textbf{0.034}$}\\
        \bottomrule
    \end{tabular}%
    }
\end{table}

These results validate our core claim: when the initial anomaly ratio is high, a single-pass unsupervised cleaning is insufficient. 
Iterative refinement is essential --- each pass yields a cleaner dataset and a more capable controller, which collects higher-quality autonomous data and enables the detector to identify previous subtle misbehaviors.
This forms a virtuous cycle that converges to oracle-level performance without any labels or human intervention.

\section{Conclusion}
\label{sec:conclusion}
We presented a self-evolving framework for robust imitation learning by iteratively cleaning the training dataset. We introduce a dual-encoder autoencoder that models the joint relationship between visual observations and driving actions, trained with a latent reference loss that deliberately degrades the reconstruction of anomalous vision-action pairs while preserving accurate reconstruction of normal ones. 
Thresholding on PCC scores then filters misbehaviors from the training dataset. 
Our key finding is that each iteration produces a cleaner dataset, a more capable controller, and consequently higher-quality autonomously collected data, forming a virtuous cycle. 
Over four iterations on the DonkeyCar  platform, our controller's performance increases dramatically, as the mean cross-track error drops from 0.12 m on the unfiltered training dataset to 0.053 m at convergence, approaching the oracle performance of 0.049 m. 
The anomaly ratio also drops from 20\% to under 5\%.

We hope this work motivates the broader robotics and autonomous driving community to treat training data quality as a first-class concern and demonstrates that scalable, label-free dataset curation is practically achievable for learned control systems.
For future work, we plan to extend the framework to more complex driving scenarios or other robot learning domains with richer visual diversity and multi-modal action spaces. 
Additionally, we plan to investigate the relationship between controller model capacity, anomaly data volume, and total training dataset size. Understanding how these factors interact would provide practical guidance on the minimum data requirements and model complexity needed 
for the self-evolving pipeline.

\bibliographystyle{IEEEtran}
\bibliography{reference}

@inproceedings{gcl-generative-baseline,
  title={Generative cooperative learning for unsupervised video anomaly detection},
  author={Zaheer, M Zaigham and Mahmood, Arif and Khan, M Haris and Segu, Mattia and Yu, Fisher and Lee, Seung-Ik},
  booktitle={Proceedings of the IEEE/CVF conference on computer vision and pattern recognition},
  pages={14744--14754},
  year={2022}
}

@article{tSNE-original,
  title={Visualizing data using t-SNE.},
  author={Van der Maaten, Laurens and Hinton, Geoffrey},
  journal={Journal of machine learning research},
  volume={9},
  number={11},
  year={2008}
}

@article{kang-AE,
title = {Unsupervised long-term damage detection in an uncontrolled environment through optimal autoencoder},
journal = {Mechanical Systems and Signal Processing},
volume = {199},
pages = {110473},
year = {2023},
issn = {0888-3270},
doi = {https://doi.org/10.1016/j.ymssp.2023.110473},
url = {https://www.sciencedirect.com/science/article/pii/S0888327023003813},
author = {Kang Yang and Sungwon Kim and Joel B. Harley}
}

@article{PCC-time-series,
title = {Image encoding selection based on Pearson correlation coefficient for time series anomaly detection},
journal = {Alexandria Engineering Journal},
volume = {82},
pages = {304-322},
year = {2023},
issn = {1110-0168},
doi = {https://doi.org/10.1016/j.aej.2023.09.070},
url = {https://www.sciencedirect.com/science/article/pii/S1110016823008657},
author = {Helmy Rahadian and Steven Bandong and Augie Widyotriatmo and Endra Joelianto}
}

@article{pilotnet,
  title={The nvidia pilotnet experiments},
  author={Bojarski, Mariusz and Chen, Chenyi and Daw, Joyjit and De{\u{g}}irmenci, Alperen and Deri, Joya and Firner, Bernhard and Flepp, Beat and Gogri, Sachin and Hong, Jesse and Jackel, Lawrence and others},
  journal={arXiv preprint arXiv:2010.08776},
  year={2020}
}

@inproceedings{plank2022problem,
  title={The “problem” of human label variation: On ground truth in data, modeling and evaluation},
  author={Plank, Barbara},
  booktitle={Proceedings of the 2022 conference on empirical methods in natural language processing},
  pages={10671--10682},
  year={2022}
}

@article{yang2025improved,
  title={Improved PCA reconstruction-based unsupervised anomaly detection in uncontrolled structural health monitoring with correntropy},
  author={Yang, Kang and Lin, Zhenhan and Yang, Zekun and Tian, Zhihui and Ma, Jie and Pr{\'\i}ncipe, Jos{\'e} C and Harley, Joel B},
  journal={IEEE Transactions on Industrial Informatics},
  year={2025},
  publisher={IEEE}
}

@article{lemero2022survey,
  title={A survey on imitation learning techniques for end-to-end autonomous vehicles},
  author={Le Mero, Luc and Yi, Dewei and Dianati, Mehrdad and Mouzakitis, Alexandros},
  journal={IEEE Transactions on Intelligent Transportation Systems},
  volume={23},
  number={9},
  pages={14128--14147},
  year={2022},
  publisher={IEEE}
}

@inproceedings{florence2022implicit,
  title={Implicit behavioral cloning},
  author={Florence, Pete and Lynch, Corey and Zeng, Andy and Ramirez, Oscar A and Wahid, Ayzaan and Downs, Laura and Wong, Adrian and Lee, Johnny and Mordatch, Igor and Tompson, Jonathan},
  booktitle={Conference on robot learning},
  pages={158--168},
  year={2022},
  organization={PMLR}
}

@article{belkhale2023data,
  title={Data quality in imitation learning},
  author={Belkhale, Suneel and Cui, Yuchen and Sadigh, Dorsa},
  journal={Advances in neural information processing systems},
  volume={36},
  pages={80375--80395},
  year={2023}
}

@article{zheng2022imitation,
  title={Imitation learning: Progress, taxonomies and challenges},
  author={Zheng, Boyuan and Verma, Sunny and Zhou, Jianlong and Tsang, Ivor W and Chen, Fang},
  journal={IEEE Transactions on Neural Networks and Learning Systems},
  volume={35},
  number={5},
  pages={6322--6337},
  year={2022},
  publisher={IEEE}
}

@inproceedings{cao2022learning,
  title={Learning from imperfect demonstrations via adversarial confidence transfer},
  author={Cao, Zhangjie and Wang, Zihan and Sadigh, Dorsa},
  booktitle={2022 International Conference on Robotics and Automation (ICRA)},
  pages={441--447},
  year={2022},
  organization={IEEE}
}

@inproceedings{ross2011reduction,
  title={A reduction of imitation learning and structured prediction to no-regret online learning},
  author={Ross, St{\'e}phane and Gordon, Geoffrey and Bagnell, Drew},
  booktitle={Proceedings of the fourteenth international conference on artificial intelligence and statistics},
  pages={627--635},
  year={2011},
  organization={JMLR Workshop and Conference Proceedings}
}

@inproceedings{abbeel2004apprenticeship,
  title={Apprenticeship learning via inverse reinforcement learning},
  author={Abbeel, Pieter and Ng, Andrew Y},
  booktitle={Proceedings of the twenty-first international conference on Machine learning},
  pages={1},
  year={2004}
}

@article{nayak2021comprehensive,
  title={A comprehensive review on deep learning-based methods for video anomaly detection},
  author={Nayak, Rashmiranjan and Pati, Umesh Chandra and Das, Santos Kumar},
  journal={Image and Vision Computing},
  volume={106},
  pages={104078},
  year={2021},
  publisher={Elsevier}
}

@article{settles2009active,
  title={Active learning literature survey},
  author={Settles, Burr},
  year={2009},
  publisher={University of Wisconsin-Madison Department of Computer Sciences}
}

@article{li2024autonomous,
  title={Autonomous driving small-scale cars: A survey of recent development},
  author={Li, Dianzhao and Auerbach, Paul and Okhrin, Ostap},
  journal={IEEE Transactions on Intelligent Transportation Systems},
  year={2025},
  publisher={IEEE}
}

@misc{bloesch2025vfo,
      title={Value from Observations: Towards Large-Scale Imitation Learning via Self-Improvement}, 
      author={Michael Bloesch and Markus Wulfmeier and Philemon Brakel and Todor Davchev and Martina Zambelli and Jost Tobias Springenberg and Abbas Abdolmaleki and William F Whitney and Nicolas Heess and Roland Hafner and Martin Riedmiller},
      year={2025},
      eprint={2507.06701},
      archivePrefix={arXiv},
      primaryClass={cs.LG},
      url={https://arxiv.org/abs/2507.06701}, 
}

@INPROCEEDINGS{GOATS,
  author={Niu, Yaru and Jin, Shiyu and Zhang, Zeqing and Zhu, Jiacheng and Zhao, Ding and Zhang, Liangjun},
  booktitle={2023 IEEE/RSJ International Conference on Intelligent Robots and Systems (IROS)}, 
  title={GOATS: Goal Sampling Adaptation for Scooping with Curriculum Reinforcement Learning}, 
  year={2023},
  volume={},
  number={},
  pages={1023-1030},
  doi={10.1109/IROS55552.2023.10342221}}

@article{donkeycar,
  title={The development of an autonomous vehicle training and verification system for the purpose of teaching experiments},
  author={Wu, Chien-Chung and Wu, Yu-Cheng and Liang, Yu-Kai},
  journal={Electronics},
  volume={12},
  number={8},
  pages={1874},
  year={2023},
  publisher={MDPI}
}

@article{gao2025network,
  title={Network-disjointed Asymmetric Autoencoders for Data Compression in IoT Based Healthcare Applications},
  author={Gao, Kang and Bhuyan, Amit Kumar and Lee, Mei-Hua and Biswas, Subir},
  journal={IEEE Internet of Things Magazine},
  year={2025},
  publisher={IEEE}
}

@inproceedings{geng2025unsupervised,
  title={Unsupervised Anomaly Detection Improves Imitation Learning for Autonomous Racing},
  author={Geng, Yuang and Zhou, Yang and Zhang, Yuyang and Zhang, Zhongzheng Ren and Yang, Kang and Ruble, Tyler and Vidal, Giancarlo and Ruchkin, Ivan},
  booktitle={2025 IEEE/RSJ International Conference on Intelligent Robots and Systems (IROS)},
  pages={11654--11660},
  year={2025},
  organization={IEEE}
}

@article{zhao2026lyapunov,
  title={Lyapunov-Based Inverse Reinforcement Learning of Vehicle-Following Dynamics From Traffic Data},
  author={Zhao, Xinshi and Liu, Di and Baldi, Simone and Hirche, Sandra},
  journal={IEEE Transactions on Intelligent Transportation Systems},
  year={2026},
  publisher={IEEE}
}

\end{document}